\documentclass[11pt]{article}
\usepackage[a4paper,margin=24mm]{geometry}
\usepackage{amsmath,amssymb,booktabs,graphicx,xcolor,hyperref}
\definecolor{linkink}{HTML}{145A70}
\hypersetup{colorlinks=true,linkcolor=linkink,citecolor=linkink,urlcolor=linkink,pdftitle={Before or After the Last Recurrent Update? Supervised Answer Interfaces on a Permutation Task},pdfauthor={Mahesh Reddy Pagadala}}
\title{Before or After the Last Recurrent Update? Supervised Answer Interfaces on a Permutation Task}
\author{Mahesh Reddy Pagadala\\\texttt{mahesh15116@gmail.com}}
\date{December 2026}
\begin{document}
\maketitle
\begin{abstract}
We study whether an intermediate answer can support terminal prediction when an additional recurrent transition performs poorly. We freeze recurrent multilayer perceptrons trained to execute three operations on ten-bit strings and fit separate fourth-answer decoders. When both decoders receive the same final operation demonstration and have the same architecture, decoding from the third instead of fourth state improves mean accuracy by 26--39 percentage points on two held-out sequence groups in two partitions. An initial equal-access test and a fresh crossed-seed confirmation both miss their prespecified replication criterion. A second comparison supplies the final demonstration alongside a ten-dimensional representation of the third state. The original task-supervised readout outperforms equal-dimensional principal-component and random projections by at least five points on both sequence groups in seven of eight seeds in each partition. A fresh affine probe fitted with the original prefix targets recovers the readout's downstream accuracy to within one point in all eight seeds per partition. Continuous and signed predictions perform similarly. The results establish a conditional benefit of task-supervised intermediate interfaces for separately trained terminal decoding on a single synthetic task, not a general rule for removing recurrent layers or preserving state for subsequent computation.
\end{abstract}

\section{Introduction}
A correct intermediate prediction does not guarantee that the next invocation of a recurrent transition will produce a correct answer. Even if a state admits a suitable readout, a subsequent learned computation may not exploit the same representation. Readout failure is also not proof of information loss: a separately trained decoder can extract information or perform further task computation.

We test this distinction on a controlled permutation task. The model is trained on three-operation programs, and a supervised terminal decoder must produce the answer after a fourth demonstrated operation. We compare two attachment points while preserving the final instruction, then ask whether a task-supervised representation of the intermediate answer is more effective than unsupervised or random projections of the same dimension. By construction, the correct intermediate answer contains everything needed for the next operation. This makes the task favourable to answer-based interfaces.

We compare terminal interfaces on frozen recurrent solvers, beginning with the positive bypass result and its mixed replication under equal access to the final demonstration. We then compare task-supervised and generic projections. Better terminal decoding does not, by itself, show that recurrence destroys useful information. A companion study \cite{samecompanion} investigates native four-step generalization under changes to supervision during training. The permutation task and some family-partition definitions are shared. Here the base solver is trained at depth three, then frozen; the outcome is a separately supervised terminal head. The model fits, interventions and principal outcomes are distinct; no result from the companion study is counted here.

\section{Related work}
Several studies have examined systematic composition in recurrent models. Li\v{s}ka et al.~\cite{liska} examine lookup-table composition, intermediate supervision and sensitivity to initialization. Ruiz et al.~\cite{ruiz} use explicit intermediate outputs to support iterative compositional decoding. Tao~\cite{tao} demonstrates a closely related gap between readable and usable intermediate grid states, including prediction feedback and trained internal-state mappings. Rather than claiming priority for that general phenomenon, we compare terminal heads attached before or after an extra frozen update with matched access to the final demonstration, and then supervised and generic projections.

Skip RNN~\cite{skip} learns when to skip recurrent state updates, whereas our boundary is fixed and the final instruction is still consumed by a decoder. Shallow-Deep Networks~\cite{kaya} study early prediction and deterioration later in a network. Unlike early exit from a completed task, our decoder must incorporate an additional operation. Concept bottleneck models~\cite{koh} are an important precedent for supervised intermediate variables feeding a downstream predictor. Our task-defined bottleneck is an answer vector, not a learned semantic vocabulary. Hewitt and Liang~\cite{hewitt} motivate control tasks for probes: their distinction between accessible information and computation by a probe is directly relevant. Our novelty claim is limited to these empirical comparisons.

\section{Task, solvers and evaluation}
\subsection{Task and frozen base network}
A payload is a ten-component sign vector $x\in\{-1,+1\}^{10}$. Operation $C$ rotates it two positions left; $D$ reverses it then rotates it one position left. At step $t$, $d_t$ concatenates a ten-sign demonstration input and its output under the requested permutation. Demonstrations for which $C$ and $D$ agree are excluded. No operation label or step index is given to the network.

The repeated transition $F$ and the original affine readout $R$ are
\[
 h_0=(x,0_{22}),\qquad
 h_t=F(h_{t-1},d_t)
 =\tanh\!\left(\tanh([h_{t-1},d_t]W_1+b_1)W_2+b_2\right),
\]
\[
 R(h)=hW_o+b_o.
\]
States have width 32; the transition hidden layer has width 96. The full base solver, including its 330-coefficient affine readout, has 8,522 parameters. In the terminal studies, all its weights are frozen. Base training uses Adam at learning rate $0.003$, 7,500 updates, batches of 128, and half the mean squared error to the final ten-sign target. Payloads and allowed three-operation words are sampled from their respective training sets. The words $CCC$ and $DDD$ are absent from base training; only $CCC$ induces a permutation absent from it. The three-step endpoint is the only supervised output during base learning.

The 1,024 payloads form 78 rotation/reflection families. Each shuffle assigns 49 families to training, ten to validation, and 19 to test. Test demonstration draws exclude the relevant payload family and ambiguous demonstrations. The task and family construction are the same across partitions; the two later partitions overlap in three of their 19 test families. All new solvers are kept, with no selection by later accuracy.

\subsection{Fourth-step decoder splits and outcomes}
There are 16 four-operation words and eight final permutations. Four permutations are implemented by three words each, and four by singleton words. In each of three complementary rotations (folds 0--2), the decoder trains on eight words, two from each triple, and tests on four withheld equivalent words and four singleton words. The equivalent group tests unseen histories with familiar final permutations; the singleton group tests final permutations absent from \emph{decoder} training. Both groups use held-out payload families and familiar operators. The singleton words are held out in all three rotations.

Two further folds train on prefixes with even or odd numbers of $D$s, respectively, and test on the other subset. Every prefix appears with both possible final instructions. This balanced-prefix design tests dependence on the instruction with both alternatives covered in training. A paired variant requires both different target answers to be correct for a shared payload, prefix and final demonstration input where only the demonstration output differs. Pairs with identical targets are excluded from the paired calculation.

Each terminal head is trained on 8,192 labelled examples per fold, with training-only standardization, one tanh hidden layer, ten affine outputs, squared error and 1,024 Adam updates (batch 256, learning rate $0.003$). The tests use 2,048 draws per word. Draws and batch order are shared among arms; from the equal-access study onward there are two decoder restarts and matched initializations for equal shapes. No gradients enter the base network. An example counts as exact if every target bit has a positive signed margin. Bit-level scores are supplementary. We average exact accuracy over restarts and folds within each model, then give each base model equal weight. The three rotation folds define the two primary outcomes; balanced-prefix folds are reported separately.

\begin{table}[ht]
\centering\small
\caption{Provenance of the decoder experiments. The same seeds crossed with two partitions share initialization and training-stream identifiers. A fresh seed does not constitute a new task.}
\begin{tabular}{llll}
\toprule
Stage & Base seeds & Family partition(s) & Role \\
\midrule
5E--5F & 510--517 & 2800 & Initial attachment and answer test \\
5G & 610--617; 618--625 & 5700; 5701 & Equal-access test \\
5H exploration & 610--625 & both & Reused and crossed cells \\
5H confirmation & 630--637 & both & Fresh crossed-seed test \\
5I & 640--647 & both & Projection controls \\
5J & 660--667 & both & Refit and QR basis \\
\bottomrule
\end{tabular}
\label{tab:cohorts}
\end{table}

\section{Terminal decoding before or after a fourth update}
\subsection{Initial comparison: unequal instruction access}
The initial frozen comparison (5E) fits a head to $h_4=F(h_3,d_4)$ or directly to $[h_3,d_4]$. The former has 128 hidden units (5,514 fitted parameters); the latter has 87 (5,491). A random-update control substitutes the transition's original untrained weights only for the last call, and a prefix-only control never receives the fourth demonstration. A width-128 bypass tests sensitivity to head width. The original 5E trained and random comparator results had been observed before the bypass study; its five-point rule was set before fitting the new arms.

\begin{table}[ht]
\centering\small
\caption{Initial comparison on partition 2800 (5E/5F). Exact accuracy (\%). The last column evaluates balanced held-out prefixes. The full-state and output heads are separately fitted.}
\begin{tabular}{lrrrr}
\toprule
Path & Fitted parameters & Equivalent & Singleton & Balanced \\
\midrule
Trained update, $h_4$ & 5,514 & 56.98 & 54.96 & 71.54 \\
Random update, 128 & 5,514 & 37.36 & 41.03 & 54.53 \\
$[h_3,d_4]$, width 87 & 5,491 & 89.11 & 89.40 & 98.16 \\
$[h_3,d_4]$, width 128 & 8,074 & 90.93 & 90.13 & 98.20 \\
$h_3$ only & 5,514 & 11.76 & 45.73 & 23.47 \\
$[\operatorname{sign}R(h_3),d_4]$, width 134 & 5,504 & 98.17 & 97.12 & 98.23 \\
$[R(h_3),d_4]$, width 134 & 5,504 & 98.14 & 97.11 & 98.22 \\
True answer, width 134 & 5,504 & 99.63 & 99.81 & 100.00 \\
Signs, known permutation rule & 0 & 98.53 & 97.30 & 98.23 \\
\bottomrule
\end{tabular}
\label{tab:initial}
\end{table}

The near-parameter-matched bypass gains 32.13 and 34.44 percentage points (pp) on the equivalent and singleton groups. Seven of eight models meet the prespecified rule of at least five points on both groups. Seed 516 loses 12.30 and 8.96 points; it remains in every average. On balanced prefixes the bypass succeeds on both distinct answers in 98.04\% of qualifying pairs, whereas a prefix-only head succeeds on none. These data show that directly supplying the inputs of the fourth update is useful to the fitted head. However, the comparator lacks direct demonstration access, so these results do not isolate the update.

In 5F, replacing the full state with its predicted signs meets the prespecified five-point tolerance on both groups in all eight models. The descriptive gains are 9.07 and 7.72 pp; omitting fold 0 in a post-hoc sensitivity check reduces them to 2.80 and 1.41 pp. The fold lacking $CD$ endings in decoder training accounts for much of the gain. On the balanced prefixes the sign advantage is only 0.064 pp. Continuous and signed outputs are close in aggregate; there is no formal equivalence test. The known-rule reference identifies the demonstrated permutation and applies it to the prefix prediction. Because the operators are bijective, its exact success is exactly prefix-prediction success. Matching aggregate accuracy does not establish identical learned algorithms.

\subsection{Equal-access comparison and confirmation}
The equal-access comparison (5G) fits $G_E([h_4,d_4])$ and $G_B([h_3,d_4])$, both one-hidden-layer networks with 52 inputs, 87 hidden units, 5,491 fitted parameters and matched decoder initialization and batch schedules. Both receive exactly the same demonstration. The recurrent state differs; input standardization is fitted separately on training examples. Matching instruction access controls one difference, but the decoder still receives a different state representation.

The rule, written before fitting, requires at least five points of improvement on \emph{both} primary groups in at least seven of eight seeds in \emph{each} partition. A reverse rule applies symmetrically. We retain the original outcome rather than aggregating partitions to pass the rule retrospectively.

\begin{table}[ht]
\centering\small
\caption{Equal-access attachment comparison. Exact accuracy (\%); differences are percentage points from unrounded means. Both heads see the final demonstration. The fresh 5H confirmation uses the same eight seed identifiers on both partitions; the 5G seeds are disjoint.}
\begin{tabular}{llrrrrrr}
\toprule
Stage & Partition & \multicolumn{2}{c}{Equivalent} & \multicolumn{2}{c}{Singleton} & Balanced & Joint \\
 & & $h_4$ & $h_3$ & $h_4$ & $h_3$ & gain & gate \\
\midrule
5G & 5700 & 57.44 & 94.71 & 56.93 & 95.52 & +26.22 & 8/8 \\
5G & 5701 & 63.96 & 89.93 & 62.40 & 91.22 & +22.38 & 5/8 \\
5H & 5700 & 64.64 & 90.86 & 64.50 & 90.68 & +17.34 & 6/8 \\
5H & 5701 & 60.71 & 92.53 & 60.51 & 92.37 & +25.74 & 8/8 \\
\bottomrule
\end{tabular}
\label{tab:equal}
\end{table}

In 5G, mean gains on equivalent and singleton sequences are 37.26 and 38.59 pp on partition 5700, and 25.97 and 28.83 pp on 5701. Both the primary and separate balanced rules yield eight and five successes respectively, including when scored by decoder restart. The replication criterion is therefore not met in both partitions. Providing direct instruction access to the fourth-state head changes mean scores by less than one point relative to the original 32-input comparator; that comparison also narrows the head. Access alone is not isolated.

A crossover (5H exploration) evaluates the 16 earlier seeds on both partitions; 11 clear the joint rule on both, three only on 5700, one only on 5701, and one on neither. The two strong exceptions 619 and 622 change from small gains to more than 46 pp on the equivalent group across partitions. A fresh confirmation with seeds 630--637 crossed with both partitions finds positive gains on both primary groups in all eight seeds in each partition, but only six of eight clear the five-point rule on 5700 versus eight on 5701. The confirmation also falls short of the joint criterion. Partition changes include family assignment and demonstration draws, while seeds affect initialization and training streams. These experiments do not identify the source of the seed-by-partition interaction.

In the same fresh 5H models the 134-unit heads on $R(h_3)$ and $\operatorname{sign}R(h_3)$ receive identical demonstrations and budgets. No seed meets the five-point rule in either direction. Differences between primary group means are below 0.04 pp in absolute value. Both scores are near ceiling. Their small difference does not show that rounding helps decoding or that the representations are statistically equivalent.

\section{Does a supervised projection matter?}
\subsection{Matched projection controls}
In 5I, we compare task supervision with compression alone. It fixes $h_3$ and the demonstration and compares the native learned affine output $L$, top ten training-only PCA scores $P$, three ten-dimensional Gaussian QR orthonormal random projections $R_0,R_1,R_2$, and one orthogonally transformed continuous readout $T$. Each ten-dimensional interface plus the demonstration uses a width-134 terminal head (5,504 fitted coefficients). The full state $F$ uses width 87 and 5,491 coefficients as a near-budget-matched reference. A projection is fitted only on decoder training states where appropriate; the learned readout already received three-step task labels in base training. No fourth-step test labels enter the projections.

Before new training, the joint rule requires $L$ to exceed both PCA and the mean random score by five pp on both primary groups in the same seven of eight seeds per partition. This compares decoder efficacy at a fixed input width and budget, not equal information or equal supervision history.

\begin{table}[ht]
\centering\small
\caption{Projection study (5I), exact accuracy (\%). $R$ is the mean of three random-projection accuracies, not an ensemble. $T$ is the rotated native readout with a newly trained decoder.}
\begin{tabular}{llrrrrr}
\toprule
Partition & Group & Native $L$ & PCA $P$ & Random $R$ & Rotated $T$ & Full $F$ \\
\midrule
5700 & Equivalent & 99.323 & 73.160 & 42.376 & 99.290 & 89.543 \\
 & Singleton & 99.138 & 63.242 & 36.455 & 99.118 & 90.352 \\
 & Balanced & 99.301 & 85.791 & 55.665 & 99.298 & 99.213 \\
5701 & Equivalent & 98.407 & 76.830 & 40.903 & 97.798 & 89.242 \\
 & Singleton & 98.744 & 70.730 & 39.642 & 98.415 & 91.561 \\
 & Balanced & 98.618 & 88.427 & 54.931 & 98.606 & 98.558 \\
\bottomrule
\end{tabular}
\label{tab:projection}
\end{table}

\begin{figure}[ht]
\centering
\includegraphics[width=.96\linewidth]{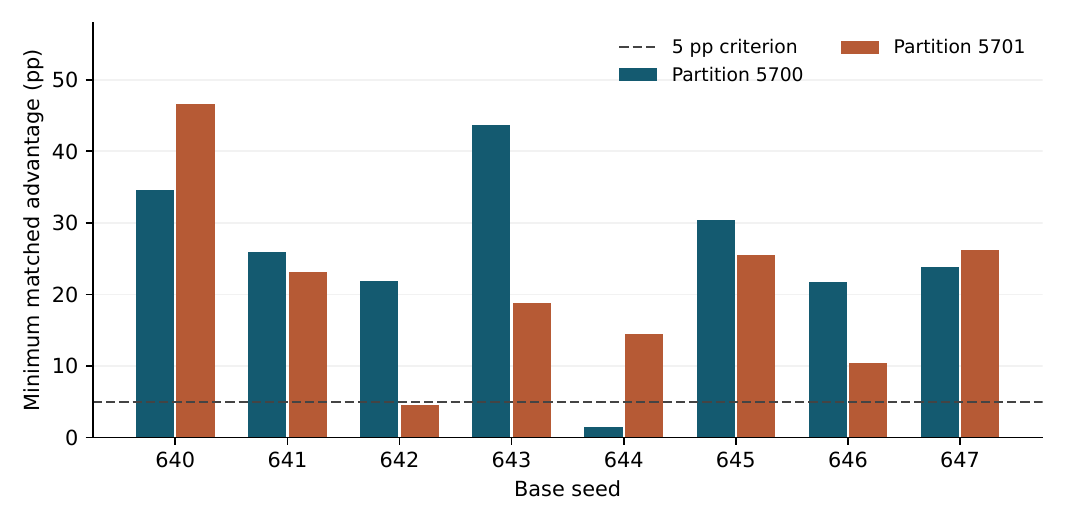}
\caption{Model-level 5I joint margin: the minimum of the native-minus-PCA and native-minus-mean-random differences on the two primary groups. The five-point criterion is met by seven of eight seeds per partition. Shared seeds do not create independent tasks.}
\label{fig:gate}
\end{figure}

The joint rule passes at its threshold on both partitions (7/8 and 7/8); each decoder restart gives the same counts. All eight seeds in each partition pass against mean random. Against PCA, seed 644 on 5700 gains 1.62 and 1.41 points, and seed 642 on 5701 gains 4.55 and 5.68 points. Both exceptions remain in the analysis. Mean native advantages over PCA range from 21.58 to 35.90 pp on the two primary groups. The largest full-state deficits occur in fold 0: native minus full ranges from 19.71 to 26.46 pp on the two groups. On balanced folds the corresponding mean deficits are less than 0.1 pp. Thus the main result is not a general preference for fewer coordinates; the task-supervised answer is particularly useful in the less balanced composition splits.

PCA retains an average 87.92\% of centred training-state variance, but retained variance is not the downstream target. Mean squared cosine of principal angles between PCA and the learned span is 0.490. The rotated readout is descriptively close after decoder retraining (largest primary mean change 0.609 pp). This test of a downstream refit is not an intervention on the base training objective or a claim of coordinate invariance for a fixed decoder.

\subsection{Refitting the task-supervised readout}
The 5J test asks whether the native weights are necessary for the terminal result. A new affine probe $A$ is fitted from the final frozen third states to the original ten prefix targets. It replays the original 7,500 batches of 128 examples (960,000 including repeated examples), using streamed double-precision normal equations. It receives no native readout weights and no fourth-step labels during the probe fit. The original readout and new probe have the same supervised targets and replayed examples, but the state distributions during native learning differ from the final frozen states. The task and the two family partitions are reused with fresh seeds.

The terminal heads all receive ten interface values and the same demonstration, are trained independently with the same width-134 architecture, and use paired starts. The five interface classes are native $L$, new affine $A$, thin-QR orthonormal basis $Q$ of the native span, training-only PCA $P$ and the average of three random projection accuracies $R$. The pre-recorded practical-recovery rule requires $|A-L|\leq1$ pp on both primary groups in at least seven of eight seeds in each partition, with a separate control-advantage rule against PCA and mean random at five pp. The recovery margin is a deterministic decision rule, not a population equivalence test.

\begin{table}[ht]
\centering\small
\caption{Refitted-probe study (5J), exact accuracy (\%). The same terminal architecture and instruction are used for all interfaces.}
\begin{tabular}{llrrrrr}
\toprule
Partition & Group & Native $L$ & Probe $A$ & QR $Q$ & PCA $P$ & Random $R$ \\
\midrule
5700 & Equivalent & 99.200 & 99.203 & 99.202 & 84.344 & 47.589 \\
 & Singleton & 98.909 & 98.904 & 98.897 & 79.111 & 42.646 \\
 & Balanced & 99.154 & 99.154 & 99.154 & 92.564 & 59.552 \\
5701 & Equivalent & 98.341 & 98.350 & 98.292 & 78.318 & 40.959 \\
 & Singleton & 97.078 & 97.087 & 97.066 & 70.871 & 36.082 \\
 & Balanced & 98.148 & 98.148 & 98.142 & 86.036 & 52.266 \\
\bottomrule
\end{tabular}
\label{tab:probe}
\end{table}

All eight seeds in each partition meet the recovery margin, and the QR basis also meets its descriptive closeness check. The maximum absolute seed-level probe--native gap is approximately 0.073 pp on the primary groups. The control-advantage rule passes eight of eight on 5700 and seven on 5701; the retained exception, seed 666 on 5701, has a minimum advantage of 4.209 pp. Both restarts yield the same gate counts. Native--probe mean span overlap (mean squared cosine of the ten principal angles) is 0.996 and 0.995. These data are consistent with recovery of a supervised answer span by fitting the same target to frozen states. They do not establish a unique or necessary subspace.

\section{Interpretation, cost and limitations}
\paragraph{Why compression need not be the mechanism.}
A continuous learned interface is affine. For a state $h$, readout matrix $M$, bias $b$ and first-layer weights $U,V$ on the readout and demonstration respectively, the decoder preactivation is
\[
(hM+b)U+dV+c=h(MU)+dV+(bU+c).
\]
Training-only affine standardization can also be absorbed into the coefficients. A full-state head of the same width can therefore express that continuous interface by constraining its state-weight block to rank at most ten. This does not establish equivalence between the actual width-87 and width-134 comparisons, nor does it fold in a sign nonlinearity. This construction explains how task-aligned features might help learning without adding information.

\paragraph{Arithmetic costs.}
The shared transition uses $52\cdot96+96\cdot32=8{,}064$ dense multiply-accumulates (MACs) per call. The conventional fitted fourth-update path in 5E uses 37,632 MACs including the common three calls and a 128-unit output head. The 87-unit full-state bypass uses 29,586, a 21.38\% reduction relative to that fitted path or 9.18\% relative to the original unmodified base model's 32,576. The 134-unit sign or continuous path uses 29,872 including the frozen affine projection (320 MACs), slightly more than the full-state bypass. The equal-access enhanced and bypass heads have the same 5,394-MAC head cost; skipping the additional call removes 8,064 dense MACs in that comparison. These are arithmetic estimates excluding activations, scaling, sign operations, bias, memory access and hardware overhead. They are not measured runtime, power or whole-model parameter savings. The shared recurrent weights still exist.

\paragraph{What remains unresolved.}
All principal results concern one synthetic task, one recurrent MLP design, a ten-bit answer sufficient for every next operation, known program boundaries and additional terminal supervision. The projection comparison is not a comparison of equal supervision: PCA and random projections receive no prefix labels. The same task and overlapping family partitions are reused; seed-level contrasts are descriptive, and repeated payload draws and folds are not independent model replicates. Individual protocols were recorded before their own fits, but the programme is adaptive and no external preregistration exists. The strong projection results were selected for this manuscript after earlier experiments. We do not claim a general law of recurrence, a mechanism for language models, or evidence that a correct terminal answer is a state that can be reused for step five. A task in which the intermediate answer omits necessary future information could behave differently. A clean independent test would vary architecture, available intermediate information and continuation length.

\section{Conclusion}
The fixed terminal decoder can benefit from the inputs of a poorly performing extra recurrent update, but the equal-access and fresh confirmation studies miss their joint replication rule. In the controlled projection comparison, a task-supervised intermediate answer was more effective as a ten-dimensional terminal-decoder input than generic projections on these synthetic splits. A new probe trained on the same prefix targets recovers the native readout's downstream performance, and signs are descriptively close to continuous outputs. These experiments address terminal supervision: an accessible answer need not be a reusable state. They do not give a general solution to compositional extrapolation.

\appendix
\section{Earlier motivation: length and readout failure}
These earlier observations motivated the terminal studies; they are not independent replications of the later projection outcome. In two earlier cohorts (12 and 16 models), 19 of the 64 six-step words implement a function also present among the six three-step training words. Exact accuracy on matched functions falls from 99.08\% to 1.32\% in the first cohort and 98.09\% to 0.09\% in the second. Equal weighting of final functions yields nearly the same scores. Re-encoding the predicted three-step signs as a new initial state, then applying the remaining three operations, raises all-word six-step exact accuracy to 97.89\% and 96.17\%, versus uninterrupted recurrence at 1.39\% and 0.09\%. This controlled example does not eliminate history effects, or demonstrate that intermediate outputs always suffice on other tasks.

On the later eight 5E base models, a separately trained affine readout of the fourth state scores 40.32\% versus the native head's 0.50\%; a new width-128 tanh decoder scores 71.44\%, but its shuffled-label control scores 0.146\%. These decoders receive four-step supervision. The original head need not be the best decoder of the fourth state; a stronger decoder may perform part of the task itself. An early sequence-held-out experiment inadvertently withheld all words with $C$ in position three, motivating the complementary rotations. Under the subsequent rotations, a random terminal update is inferior to the trained update but still leaves useful features accessible to a trained decoder. These observations motivated bypass rather than demonstrating information destruction.

\begin{table}[ht]
\centering\small
\caption{Decision ledger. Counts use the prespecified operational rules, not confidence claims. Each partition is kept separate. A dash means the initial experiment used only one partition.}
\begin{tabular}{llll}
\toprule
Study & Rule & Counts & Decision \\
\midrule
5E & Full bypass vs conventional, five pp & 7/8; -- & Pass (unequal access) \\
5F & Signs within five pp of full & 8/8; -- & Pass (tolerance) \\
5G & Equal-access bypass, five pp & 8/8; 5/8 & Mixed \\
5H & Fresh equal-access bypass, five pp & 6/8; 8/8 & Mixed \\
5H & Sign vs raw, five pp & 0/8; 0/8 & Mixed, near ceiling \\
5I & Native vs PCA and mean random & 7/8; 7/8 & Pass \\
5J & Refit within one pp of native & 8/8; 8/8 & Pass \\
5J & Refit vs PCA and mean random & 8/8; 7/8 & Pass \\
\bottomrule
\end{tabular}
\end{table}

\section{Reproducibility and evidence availability}
The experiment protocols, count tables, reports and training scripts are retained in the author's research repository, \url{https://github.com/lonewolf15116/selective-layer-reuse}. At manuscript preparation it is access-restricted; external reproduction is not yet established. The relevant archive paths are \texttt{phase5e}, \texttt{phase5f}, \texttt{phase5g}, \texttt{phase5h}, \texttt{phase5i}, \texttt{phase5j}, and \texttt{manuscript/REFEREE\_0\_9.md}. The phase directories distinguish fixed rules from later exploratory checks. Scripts regenerate checkpoints with Python/NumPy and single-threaded BLAS; numerical hashes refer to the original environment and can depend on numerical libraries. The terminal tables for 5G--5J were independently recomputed from stored evaluation counts during manuscript preparation. This checks arithmetic and decision logic, not independent replication of learned weights. The prior historical manuscript and recorded failure decisions are retained unchanged.

\section*{Acknowledgements and use of AI assistance}
OpenAI's ChatGPT and Codex were used to assist with research planning, experimental design, implementation and execution workflows, analysis of recorded evidence, literature checks, and manuscript drafting and revision. The computational evidence consists of the retained scripts and execution records; AI-assisted review and count verification do not constitute independent peer review or external replication. The author directed the research, evaluated the findings, determined the scope of the conclusions, and takes responsibility for the scientific content and integrity of the manuscript.

\end{document}